%% file: main.tex
\documentclass[letterpaper]{article} 
\usepackage[preprint]{aaai2027}  
\usepackage[hyphens]{url}  
\usepackage{graphicx} 
\usepackage{natbib}  
\usepackage{caption} 
\usepackage{booktabs}
\usepackage{amsmath}

\graphicspath{{figures/}}

\title{Seeing Through Corneal Reflections: Open-Vocabulary Object Recognition from Corneal Imagery}
\author{%
  Shiqiang Wang\textsuperscript{1},
  Shilei Huang\textsuperscript{2},
  Mingxu Zhou\textsuperscript{3},
  Yuxiang Ren\textsuperscript{4}\corresponding
}
\affiliations{%
  \textsuperscript{1}Dalian University of Technology \qquad
  \textsuperscript{2}University of New South Wales\\
  \textsuperscript{3}Tianjin University \qquad
  \textsuperscript{4}Nanjing University%
}

\begin{document}

\maketitle

\begin{abstract}
\input{sections/00_abstract}
\end{abstract}


\input{sections/01_introduction}

\input{sections/02_related_work}
\input{sections/03_method}
\input{sections/04_experiments_and_results}
\input{sections/05_conclusion}

\bibliography{references}


\end{document}


\raggedbottom

\maketitle
\appendix
\makeatletter
\@addtoreset{figure}{section}
\@addtoreset{table}{section}
\@addtoreset{equation}{section}
\makeatother
\renewcommand{\thefigure}{\thesection\arabic{figure}}
\renewcommand{\thetable}{\thesection\arabic{table}}
\renewcommand{\theequation}{\thesection\arabic{equation}}
\input{sections/06_appendix}

%% file: sections/00_abstract.tex
The human cornea naturally reflects the surrounding scene, providing an unobtrusive modality for ambient perception. However, corneal reflections are severely degraded by iris texture interference, spherical distortion, motion blur, and optical attenuation, making direct semantic recognition highly unreliable. We propose a unified framework comprising an optics-guided prompt synthesis pipeline, degradation-aware reflection enhancement, and open-vocabulary object recognition. The pipeline injects corneal optical priors into a generative model to construct a paired synthetic dataset of degraded and clear corneal reflections. We then train REDA-Net using scene-guided privileged-context training, in which paired scene images guide the contextual stream only during training, while inference requires only duplicated degraded reflections. A vision-language model then performs zero-shot open-vocabulary recognition on the enhanced reflection. On the controlled synthetic benchmark, our framework increases semantic-match accuracy from 51.50\% to 66.17\% over direct VLM inference on degraded reflections, while achieving an end-to-end inference latency of 3.53~s on edge devices. To our knowledge, this is the first systematic framework for direct open-vocabulary object recognition from human eye images, providing a technical foundation toward privacy-preserving wearable perception through synthetic training data and on-device inference.

%% file: sections/01_introduction.tex
\section{Introduction}

\begin{figure}[t]
  \centering
  \includegraphics[width=\linewidth]{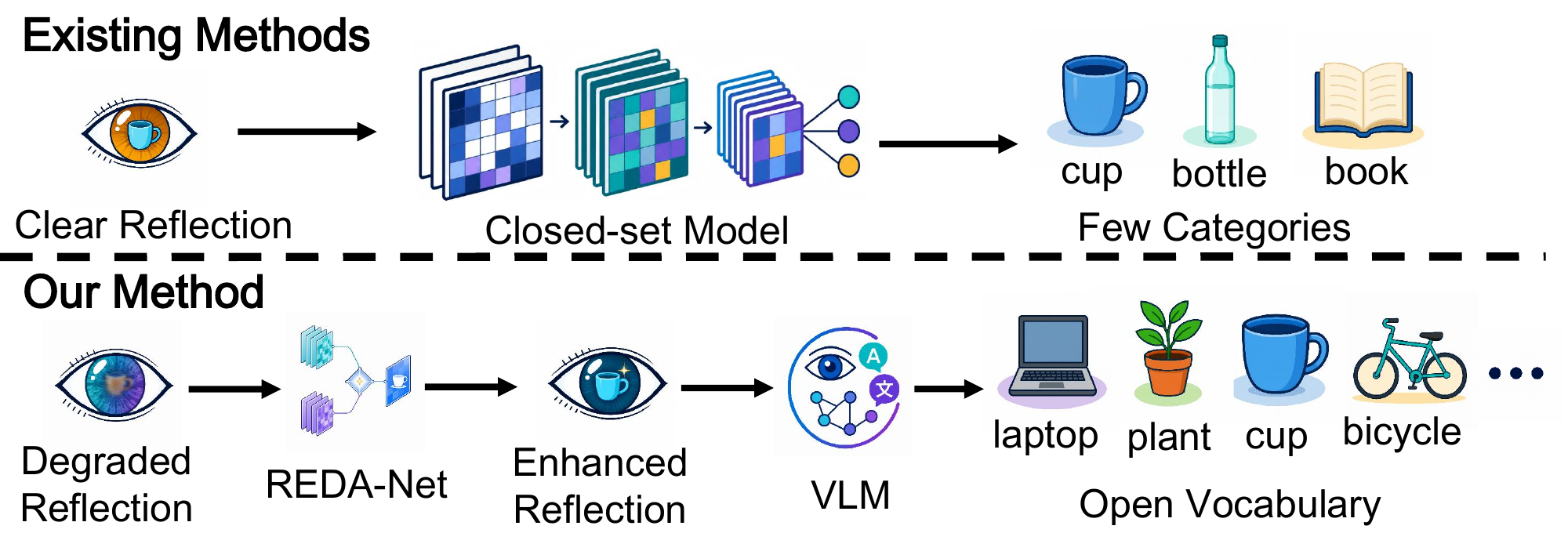}
  \caption{Comparison with existing corneal-recognition methods. Existing methods assume clear reflections and predict from a small closed label set. Our pipeline enhances degraded reflections with REDA-Net before open-vocabulary recognition with a VLM.}
  \label{fig:contrast}
\end{figure}

The human eye is a natural catadioptric sensor~\cite{nishino2004eyes}: the corneal surface continuously reflects a wide surrounding field, making wearable eye cameras an unobtrusive egocentric scene source~\cite{betancourt2015evolution}. Corneal reflections provide a gaze-aligned perspective. Recovering faint scene information from eye images therefore offers strong potential for always-on wearable perception, including activity recognition, human--object interaction logging, and context-aware assistive systems~\cite{damen2018scaling,grauman2022ego4d}. However, robust semantic understanding from corneal reflections remains largely unsolved because the reflected signal is extremely weak, heavily degraded, and embedded in unconstrained environments without a fixed semantic vocabulary. Figure~\ref{fig:contrast} contrasts our enhancement-based open-vocabulary pipeline with prior methods that assume clear reflections and closed label sets.

The first challenge stems from the physics of corneal reflection formation. The reflected signal~\cite{du2024method} is attenuated by low corneal reflectance, distorted by spherical projection, and entangled with dominant iris texture. Under real capture conditions, it is further corrupted by motion blur, specular highlights, eyelash occlusion, and severe iris interference. Existing restoration methods---including transformer-based networks~\cite{liang2021swinir}, GAN-based approaches~\cite{ledig2017photo}, and diffusion models~\cite{saharia2022palette,xia2023diffir,lin2024diffbir}---generally assume that degraded observations still preserve dominant scene semantics. When directly applied to corneal reflections, these methods are frequently dominated by iris texture, oversmoothing faint reflected content or hallucinating structures, and therefore fail to recover semantically meaningful information.

The second challenge lies in the closed-world assumption adopted by prior corneal reflection recognition systems~\cite{takemura2014estimation,kaluarachchi2023corneal}, which operate only on predefined object categories. In wearable scenarios, users continuously encounter unseen objects~\cite{joseph2021towards} and environments, making fixed-category training fundamentally unscalable. Although the vision-language model (VLM)~\cite{radford2021learning} has demonstrated strong open-vocabulary recognition capability, directly applying it to degraded corneal reflections remains ineffective because the reflected content is too weak and visually ambiguous for reliable semantic interpretation.

The third challenge is the scarcity of large-scale, physically faithful paired training data~\cite{wood2016learning}. Real corneal-reflection datasets are limited by privacy constraints and the difficulty of capturing aligned degraded--clear reflection pairs. Existing synthesis methods based on naïve image compositing~\cite{dwibedi2017cut,dvornik2018modeling,kaluarachchi2023corneal,nishino2006corneal} fail to reproduce key optical properties~\cite{nair2020rit} such as spherical distortion, radial luminance falloff, and realistic iris--reflection blending, resulting in substantial domain gaps. Consequently, a unified framework for realistic synthesis, faithful reflection recovery, and open-vocabulary recognition remains largely unexplored.

In this work, we formulate corneal reflection understanding as a semantic appearance recovery problem, where weak reflected content must be disentangled from severe optical degradation and dominant iris interference. To address this challenge, we present a unified framework for open-vocabulary object recognition directly from degraded corneal reflections on resource-constrained edge devices.

Our framework consists of three components. First, we introduce an optics-guided prompt synthesis pipeline that injects corneal optical priors into a pre-trained generative model. It produces paired degraded and clear corneal reflections. Second, we design LRNet for robust iris localization and cropping. Third, we propose REDA-Net, a degradation-aware reflection enhancement architecture with dual-stream cross-attention and scene-guided privileged-context training. During training, scene images provide privileged context for learning reflection--scene semantic correspondence. During inference, duplicating the degraded reflection across both streams yields complementary local structures and global context. A lightweight VLM then performs zero-shot open-vocabulary recognition.

We evaluate our framework on the new synthetic benchmark. Our method achieves 66.17\% semantic-match accuracy for open-vocabulary recognition with 3.53~s end-to-end latency on a Raspberry Pi 5 (123.69~ms for LRNet and REDA-Net combined). 

To summarize, our main contributions are as follows:
\begin{itemize}

\item We propose an optics-guided prompt synthesis pipeline for corneal reflections that injects optical priors into generative models to construct a paired synthetic dataset without requiring real paired supervision.

\item We propose REDA-Net with scene-guided privileged-context training, which learns reflection--scene semantic correspondence from paired scene images during training while requiring only a degraded reflection during inference.

\item We present a framework for open-vocabulary object recognition directly from corneal reflections, integrating iris localization, degradation-adaptive reflection enhancement, and zero-shot VLM-based semantic understanding, thereby laying a technical foundation for wearable corneal-reflection perception on resource-constrained edge hardware.
\end{itemize}

%% file: sections/02_related_work.tex
\section{Related Work}
\label{sec:related}

\begin{figure*}[t]
  \centering
  \includegraphics[width=\textwidth]{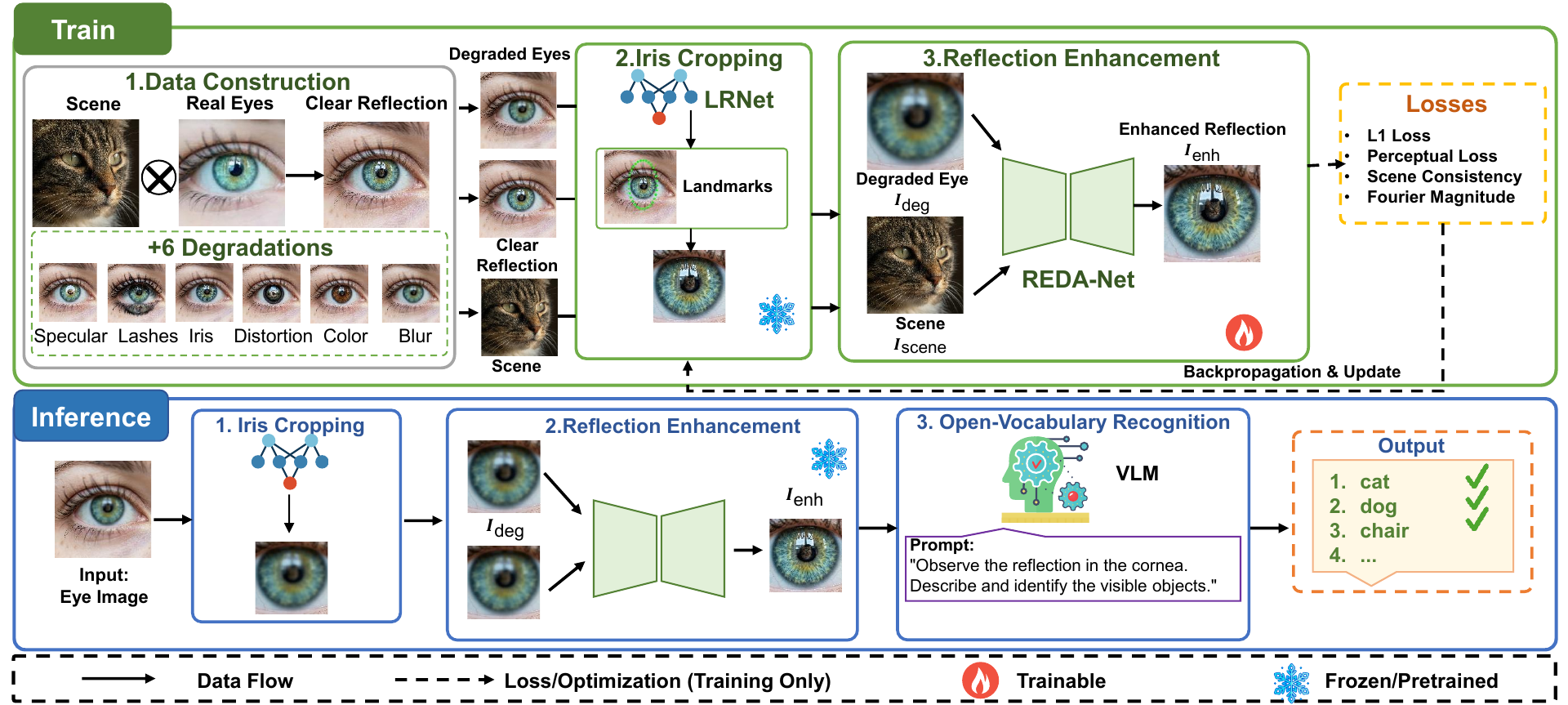}
  \caption{Overall framework for corneal reflection enhancement and open-vocabulary object recognition. Scene-guided privileged context is used only during training; inference uses duplicated degraded reflections and requires no scene image.}
  \label{fig:overall}
\end{figure*}

\subsection{Scene Understanding from Corneal Reflections}

The cornea acts as a natural catadioptric surface that captures the
surrounding environment. Early studies reconstructed panoramic scenes
from eye images using geometric models
\cite{nishino2004world,nishino2006corneal}, while Alzayer et
al.~\cite{alzayer2024seeing} jointly estimated ocular geometry and
scene radiance fields. These methods establish the feasibility of
recovering scene information from ocular imagery, but focus primarily
on scene reconstruction rather than semantic recognition.

Learning-based studies subsequently used corneal images to recognize
gaze targets or attended objects~\cite{el2017gaze,lander2018eyesense}.
Other work explored gaze-based weak supervision
\cite{mazzamuto2022weakly} and synthetic corneal reflections for
representation learning~\cite{kaluarachchi2023corneal}. However, these
methods operate with predefined category sets. Although vision-language
models enable zero-shot recognition through large-scale visual-textual
alignment~\cite{radford2021learning,minderer2022simple}, their use on
weak and severely degraded corneal reflections remains underexplored.
Our work connects reflection enhancement with open-vocabulary
recognition beyond a fixed training vocabulary.

\subsection{Corneal Reflection Enhancement and Synthesis}

General CNN-, Transformer-, GAN-, and diffusion-based restoration
methods address degradations such as noise, blur, and low resolution
\cite{ronneberger2015u,liang2021swinir,ledig2017photo,
saharia2022palette,xia2023diffir,lin2024diffbir}. Corneal imagery
presents a different setting: the target reflection is optically
attenuated, superimposed on dominant iris texture, and further affected
by spherical distortion, specular highlights, eyelashes, color
variation, and motion blur. Consequently, visually plausible
restoration does not necessarily preserve cues needed for semantic
recognition.

Physical methods separate corneal reflections using chromaticity or
radial autocorrelation~\cite{wang2005separating,nitschke2013corneal},
but are sensitive to uncontrolled acquisition conditions. Eyeglass
reflection-removal methods address a related separation problem
\cite{sandhan2017anti,zhang2018single,yi2025dl2g}, although they treat
reflections as artifacts rather than target signals. Synthetic ocular
data have also supported corneal-reflection localization and
representation learning~\cite{byrne2024precise,kaluarachchi2023corneal},
but incomplete modeling of ocular appearance and optical degradations
can introduce substantial domain gaps~\cite{shrivastava2017learning}.

Existing work therefore does not directly address how to generate
paired training data and recover reflection cues suitable for
open-vocabulary recognition. We address this gap with optics-guided
synthesis and scene-guided privileged-context training, using scene
images only during training and degraded corneal observations at
inference.

%% file: sections/03_method.tex
\section{Method}
\label{sec:methods}

Given an eye image \(I\), our framework predicts an open-vocabulary semantic label without task-specific category training. As summarized in Fig.~\ref{fig:overall}, LRNet first localizes the iris and produces a normalized degraded reflection \(I_{deg}\). REDA-Net then enhances \(I_{deg}\), and a frozen VLM interprets the enhanced reflection \(I_{enh}\) in a zero-shot manner. REDA-Net is trained on synthetic triplets \((I_{deg}, I_{clear}, I_{scene})\). The contextual stream receives \(I_{scene}\) only during training to learn reflection--scene semantic correspondence; at inference, \(I_{deg}\) is supplied to both streams, so no scene image is required. The following sections describe the paired-data synthesis pipeline, iris localization, reflection enhancement, and open-vocabulary inference.

\subsection{Optics-Guided Prompt Synthesis Pipeline}
\label{sec:data-construction}
\begin{figure*}[t]
  \centering
  \includegraphics[width=\textwidth]{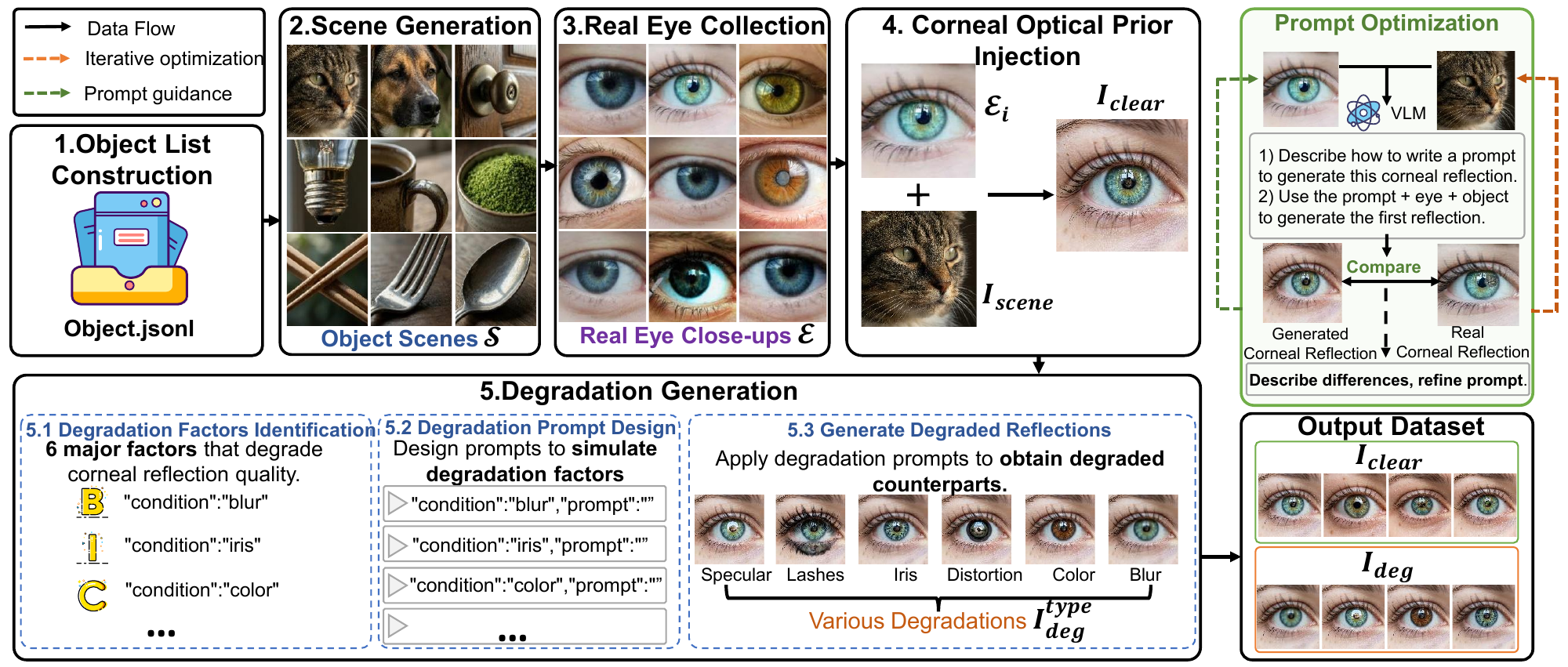}
  \caption{The data synthesis pipeline. Starting from object lists, scene images, and real eye close-ups, the optics-guided prompt synthesis pipeline generates clear reflections \(I_{clear}\), then simulates multiple degradations to produce paired \(I_{deg}\), forming the final dataset.}
  \label{fig:data_generate}
\end{figure*}
Training REDA-Net requires degraded reflections, clear targets, and corresponding scene images, but aligned real triplets are difficult to acquire. We therefore use a pre-trained generative model to fuse a scene set \(\mathcal{S}\) with an eye-image set \(\mathcal{E}\). As shown in Fig.~\ref{fig:data_generate}, optical properties of corneal reflections, including spherical distortion, radial luminance falloff, and iris--reflection blending, are encoded as natural-language constraints rather than applied as separate geometric corrections.

We optimize the prompt through a generate--evaluate--revise loop. Given a small reference set of real reflections and corresponding scenes, a VLM compares generated and real reflections in terms of distortion curvature, brightness gradients, and texture blending, then proposes revisions before the prompt is frozen for batch synthesis (Suppl. A.1).

Each eye image \(e_i \in \mathcal{E}\) is paired with multiple scenes from \(\mathcal{S}\) to generate a clear reflection \(I_{clear}\). Six degradation prompts, Specular, Lashes, Iris, Distortion, Color, and Blur, are then applied to obtain paired degraded samples \(I_{deg}\). The corresponding source scene is retained as \(I_{scene}\), yielding training triplets \((I_{deg}, I_{clear}, I_{scene})\).

\subsection{LRNet: Iris Landmark Regression Network for Iris Cropping}

\begin{figure*}[t]
  \centering
    \includegraphics[width=\textwidth]{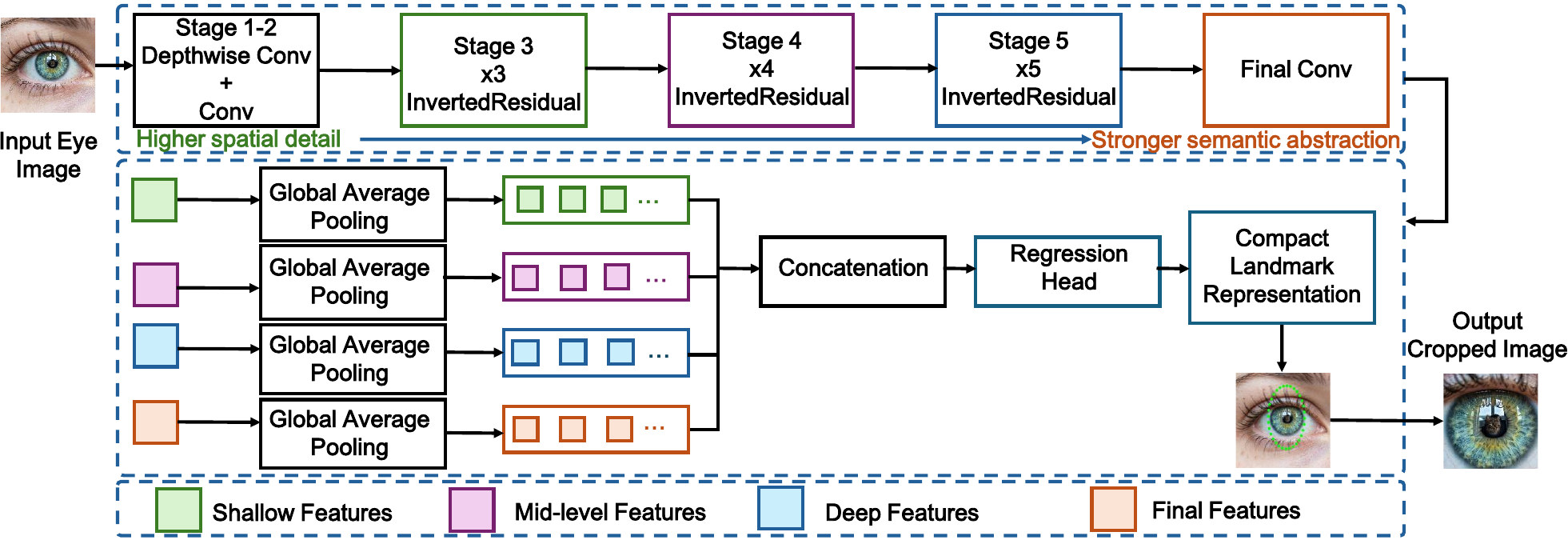}
  \caption{Architecture of LRNet. The inverted-residual backbone extracts four hierarchical feature levels, which are aggregated through global average pooling, concatenation, dimensionality reduction, and landmark regression for iris localization and cropping.}
  \label{fig:lnet}
\end{figure*}

LRNet removes the sclera, skin, and other regions that contribute little to reflection recognition. As detailed in Fig.~\ref{fig:lnet}, an inverted-residual backbone extracts hierarchical features, which are globally pooled, concatenated, and projected to a fixed set of iris-boundary landmarks. Landmarks whose distance from the geometric centroid exceeds a threshold are rejected to reduce sensitivity to occlusion and specular highlights. The inlier bounding region is expanded by a safety margin and resized to a fixed square resolution, producing \(I_{deg}\) for REDA-Net. This landmark-regression formulation avoids full-resolution segmentation and supports efficient edge inference.

\subsection{REDA-Net: Reflection Enhancement Network with Degradation-Aware Cross-Attention}

\begin{figure*}[t]
  \centering
    \includegraphics[width=\textwidth]{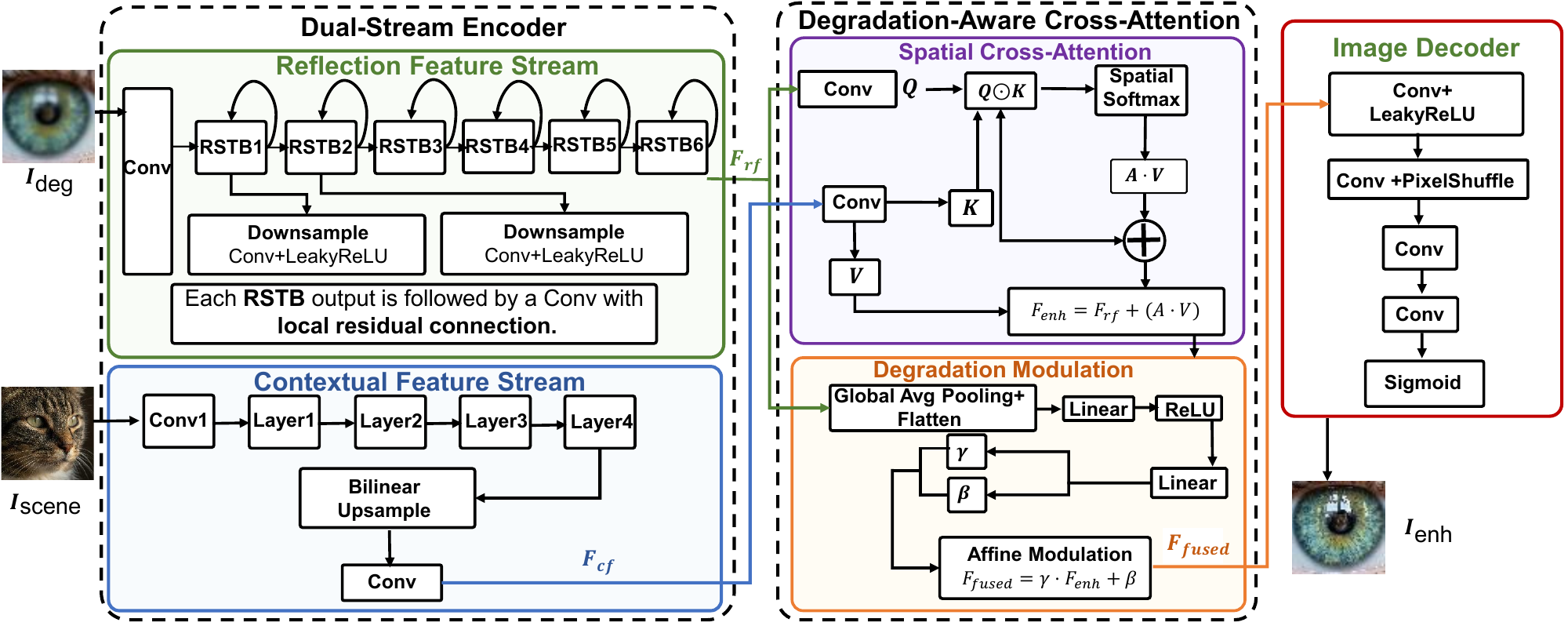}
  \caption{Architecture of REDA-Net. The depicted contextual input \(I_{scene}\) is training-only and is replaced by \(I_{deg}\) at inference. Cross-attention and degradation modulation produce \(F_{enh}=F_{rf}+A\cdot V\) and \(F_{fused}=\gamma\cdot F_{enh}+\beta\) before image decoding.}
  \label{fig:enhance_model}
\end{figure*}

REDA-Net \(\mathcal{F}_{enh}\) recovers a clear reflection \(I_{enh}\) from a degraded eye image \(I_{deg}\). The network employs dual-stream representations together with degradation-aware cross-attention to distinguish weak reflected scene content from dominant iris texture while adapting to multiple degradation patterns. As illustrated in Fig.~\ref{fig:enhance_model}, REDA-Net consists of a Dual-Stream Encoder, a Degradation-Aware Cross-Attention module, and an Image Decoder, which together form the feature-fusion and reconstruction path.

\subsubsection{Dual-Stream Encoder}

The Dual-Stream Encoder consists of two parallel branches: a reflection feature stream and a contextual feature stream. The reflection feature stream processes \(I_{deg}\) through hierarchical feature extraction blocks interleaved with downsampling layers, producing the reflection feature map \(\mathbf{F}_{rf}\). In parallel, the contextual feature stream processes auxiliary contextual inputs using a pre-trained frozen backbone truncated at a mid-level layer. The extracted feature map is projected to match the spatial resolution and channel dimension of \(\mathbf{F}_{rf}\), forming the contextual feature map \(\mathbf{F}_{cf}\). Freezing the backbone weights helps preserve stable high-level semantic representations throughout training.

\paragraph{Scene-guided privileged-context training.}
During training, we use mixed-context training to expose the contextual stream to both the paired scene and the reflection-only inference condition. For each batch, the contextual input \(I_{ctx}\) is sampled with equal probability from \(I_{scene}\) and \(I_{deg}\). The scene batches provide privileged semantic guidance for learning reflection--scene correspondence, whereas the reflection batches reduce the context discrepancy between training and inference. During inference, no scene image is required: \(I_{deg}\) is duplicated into both independently parameterized streams to extract complementary local structures and global context.

\subsubsection{Degradation-Aware Cross-Attention}

This module leverages contextual semantics to distinguish reflection content from iris texture while adapting to diverse degradation patterns. To avoid the quadratic complexity of standard cross-attention, we design a lightweight spatial attention mechanism. Let \(\mathbf{F}_{rf}\) encode local reflection details and \(\mathbf{F}_{cf}\) carry high-level contextual semantics. Query \(\mathbf{Q}\) is derived from \(\mathbf{F}_{rf}\), while key \(\mathbf{K}\) and value \(\mathbf{V}\) are derived from \(\mathbf{F}_{cf}\). The element-wise product \(\mathbf{Q} \odot \mathbf{K}\) measures per-channel consistency; summing across channels gives spatial attention logits, normalized via spatial Softmax to obtain the attention map \(\mathbf{A}\):
\begin{equation}
\mathbf{A} = \text{Softmax}_{HW}\left(\sum_{c=1}^{C} \mathbf{Q}_c \odot \mathbf{K}_c\right),
\end{equation}
reducing the complexity to linear in spatial size.
\(\mathbf{A}\) is expanded and multiplied element-wise with \(\mathbf{V}\), yielding the attention-weighted contextual feature. The enhanced feature is computed as:
\begin{equation}
\mathbf{F}_{enh} = \mathbf{F}_{rf} + (\mathbf{A} \cdot \mathbf{V}).
\end{equation}

For degradation modulation, typical multi-degradation restoration methods rely on external degradation labels or separate branches, incurring additional annotation costs. Instead, we observe that different degradation types leave distinct traces in the channel statistics of \(\mathbf{F}_{rf}\). We therefore apply global average pooling to \(\mathbf{F}_{rf}\) to obtain a channel descriptor, then pass it through linear layers to generate channel-wise scale \(\gamma\) and shift \(\beta\):
\begin{equation}
\mathbf{F}_{fused} = \gamma \cdot \mathbf{F}_{enh} + \beta.
\end{equation}
This input-driven process requires no degradation labels and naturally adapts to varying degradation intensities and unseen degradation combinations.

\subsubsection{Image Decoder}

\(\mathbf{F}_{fused}\) is refined by an activated convolution, upsampled via sub-pixel convolution, and processed by convolutional layers that progressively compress channels to the target color space, outputting the predicted reflection \(I_{enh}\).

The total training loss is defined as:
\begin{equation}
\mathcal{L} = \lambda_1\mathcal{L}_{L1} + \lambda_2\mathcal{L}_{perc} + \lambda_3\mathcal{L}_{scene} + \lambda_4\mathcal{L}_{FFT},
\end{equation}
where \(\mathcal{L}_{L1}\), \(\mathcal{L}_{perc}\), and \(\mathcal{L}_{FFT}\) denote the L1 Reconstruction Loss, Perceptual Loss, and Fourier Magnitude Loss, respectively; the last matches Fourier magnitudes.

The Scene Consistency Loss preserves reflection semantics between the enhanced reflection and its clear-reflection target:
\begin{equation}
\mathcal{L}_{scene}
=
1-
\cos
\big(
g(\Phi(I_{enh})),
g(\Phi(I_{clear}))
\big),
\end{equation}
where \(\Phi(\cdot)\) denotes features extracted from a pre-trained network, \(g(\cdot)\) denotes global feature aggregation, and \(\cos(\cdot,\cdot)\) denotes cosine similarity. This loss encourages semantic consistency between the enhanced reflection and its paired clear-reflection target. All pre-trained feature extractors and the contextual encoder remain frozen during training.

\subsection{Open-Vocabulary Object Recognition Based on Corneal Reflection}

At inference, LRNet crops \(I_{deg}\) from the input eye image and supplies it to both independently parameterized REDA-Net streams. REDA-Net produces \(I_{enh}\), which is passed to a frozen VLM with a reflection-focused prompt. The VLM returns an object label and semantic description without task-specific fine-tuning or a predefined category set. Thus, the deployed pipeline requires only one eye image and no privileged scene input.

%% file: sections/04_experiments_and_results.tex
\section{Experiments and Results}
\label{sec:experiments}

We evaluate recognition gains, component contributions, cross-VLM transfer, and edge-device cost.

\subsection{Experimental Setup}

\textbf{Datasets.}
The optics-guided synthesis pipeline (see the Optics-Guided Prompt Synthesis Pipeline subsection) produces 1,000 groups: 900 for training and validation and 100 held out for testing. Each group contains a scene image $I_{scene}$, a clear reflection $I_{clear}$, and six degraded reflections $I_{deg}$ covering Specular, Lashes, Iris, Distortion, Color, and Blur (Suppl. A.2). No eye identity, scene instance, or generation batch overlap exists between training and testing sets.

\textbf{Compared Methods.}
We compare with SwinIR~\cite{liang2021swinir}, U-Net~\cite{ronneberger2015u}, GAN~\cite{goodfellow2020generative}, DiT~\cite{peebles2023scalable}, and DDPM~\cite{ho2020denoising}. Their outputs are evaluated by the same VLM; direct inference on degraded reflections serves as the no-enhancement baseline.

\textbf{Evaluation Metrics.}
\textbf{Semantic-Match Accuracy.} We encode the VLM-predicted label and ground-truth label with BAAI/bge-base-zh-v1.5 and count predictions whose cosine similarity is at least 0.5. \textbf{Scene Consistency Score.} We compute the cosine similarity between globally pooled VGG-19 conv4\_3 features of $I_{enh}$ and $I_{clear}$.

\textbf{Implementation Details.}
Qwen-Image-Edit-2511 generates scenes for 1,000 object categories, which are paired with 50 consented eye close-ups (20 scenes per iris). The separate real-image analysis uses 280 images from 95 categories, with eyes and scenes disjoint from the synthetic training data.
LRNet uses MobileNetV2 to regress 32 landmarks and crop a $256\times256$ iris region. REDA-Net contains six RSTBs (dimension 96, depth 6, six heads, window size 8) and a frozen ResNet-18 contextual encoder. During mixed-context training, each batch uses the paired scene or the degraded reflection as contextual input with equal probability. We set $(\lambda_1,\lambda_2,\lambda_3,\lambda_4)=(1,0.1,0.05,0.01)$ and use AdamW with batch size 16. Training comprises 200 epochs at $2\times10^{-4}$ followed by 100 epochs at $5\times10^{-5}$ on four RTX 4090 GPUs. Qwen3.5-0.8B is the default recognition model. Each configuration is trained once; hence reported standard deviations describe variation across the 600 test images, not repeated runs (Suppl. B.1).
\subsection{Comparison with Baseline Methods}
\begin{figure}[ht]
  \centering
  \includegraphics[width=\linewidth]{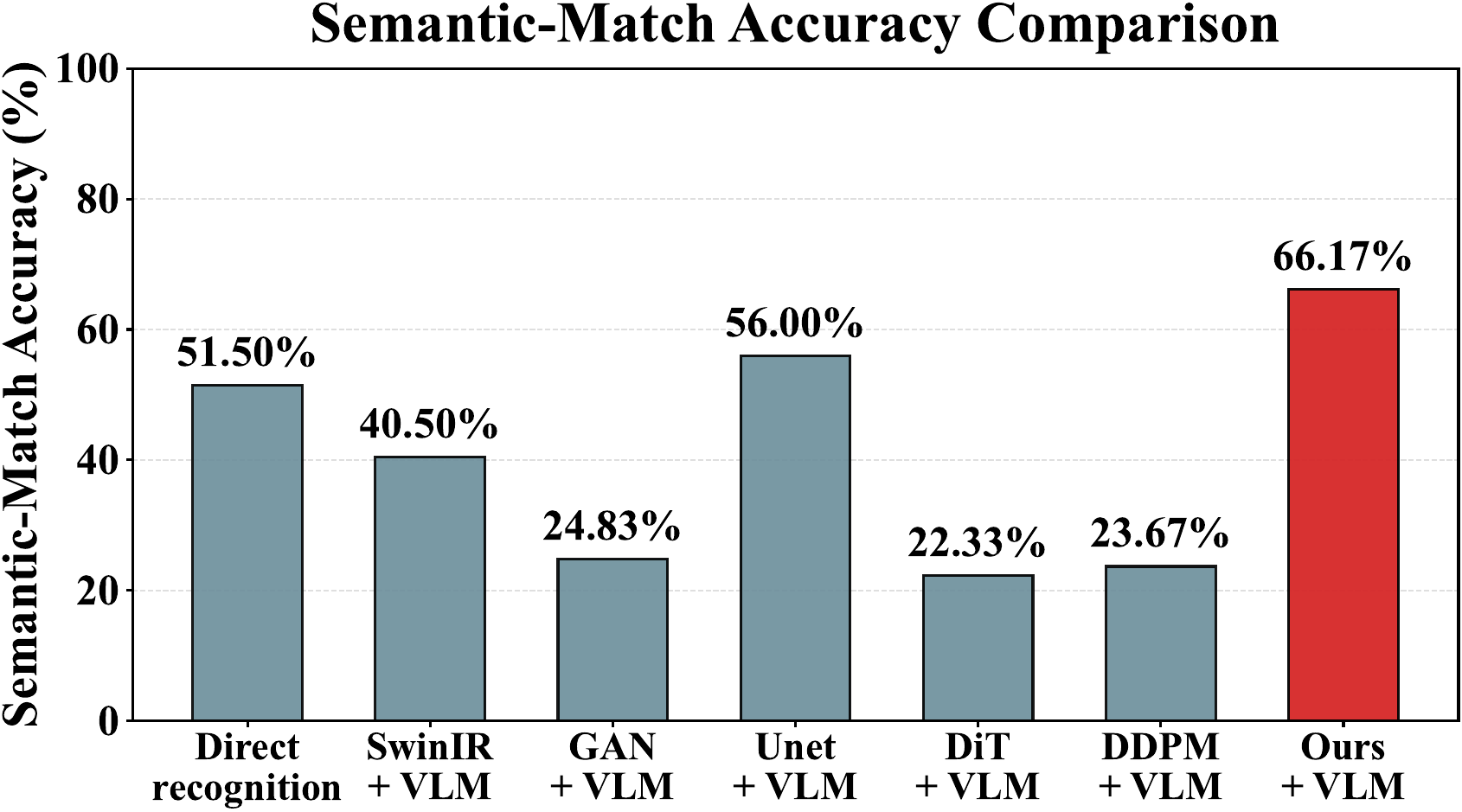}
  \caption{Quantitative comparison of semantic-match accuracy with baseline methods. Our method obtains the best performance at 66.17\%, surpassing all competing approaches.}
  \label{fig:baseline}
\end{figure}
As shown in Fig.~\ref{fig:baseline}, REDA-Net achieves 66.17\% semantic-match accuracy, outperforming U-Net (56.00\%) and direct recognition (51.50\%) by 10.17 and 14.67 percentage points, respectively. SwinIR, GAN, DiT, and DDPM obtain 40.50\%, 24.83\%, 22.33\%, and 23.67\%, respectively. Under the same recognition backend, these results show that generic restoration does not necessarily preserve the weak semantic cues required for this task.

\subsection{Ablation Studies}
\textbf{Effect of Iris Cropping.}
To disentangle the contribution of iris cropping from that of reflection enhancement, we evaluate the VLM under three input configurations, as summarized in Table~\ref{tab:cropping_enhancement}. The difference between the first two configurations measures the effect of LRNet cropping, whereas the difference between the last two measures the additional gain from REDA-Net enhancement.

\begin{table}[ht]
  \caption{Effects of iris cropping and reflection enhancement on semantic-match accuracy.}
  \label{tab:cropping_enhancement}
  \centering
  \small
  \begin{tabular}{@{}lc@{}}
    \toprule
    Input to VLM & Semantic-Match Acc.~$\uparrow$ \\
    \midrule
    Original full-eye image & 52.67\% \\
    LRNet crop & 51.50\% \\
    LRNet crop enhanced by REDA-Net & \textbf{66.17\%} \\
    \bottomrule
  \end{tabular}
\end{table}

Cropping alone changes accuracy from 52.67\% to 51.50\% ($\downarrow$1.17\%), whereas enhancement raises it to 66.17\%. Thus, the gain comes from enhancement rather than cropping; cropping mainly standardizes the input region.

\begin{table}[ht]
  \caption{Ablation results on 600 degraded test images. Scene consistency is the sample-wise mean $\pm$ standard deviation; each configuration is trained once.}
  \label{tab:ablation}
  \centering
  \small
  \setlength{\tabcolsep}{4pt}
  \begin{tabular}{@{}lcc@{}}
    \toprule
    Methods & Semantic-Match Acc.~$\uparrow$ & Scene Consistency~$\uparrow$ \\
    \midrule
    Full model & \textbf{66.17\%} & 0.49300~$\pm$~0.03631 \\
    w/o Mixed Context Training & 65.00\% & -- \\
    Degraded/degraded training control & 64.50\% & -- \\
    w/o Contextual Feature Stream & 51.17\% & 0.49153~$\pm$~0.03557 \\
    w/o Cross-Attention & 49.83\% & 0.49275~$\pm$~0.03627 \\
    w/o Degradation Modulation & 52.00\% & 0.49548~$\pm$~0.03354 \\
    w/o $\mathcal{L}_{scene}$ & 51.00\% & 0.49190~$\pm$~0.03487 \\
    \bottomrule
  \end{tabular}
\end{table}

Across the component ablations, removing cross-attention causes the largest accuracy drop ($\downarrow$16.34\%), followed by the scene-consistency loss ($\downarrow$15.17\%), contextual stream ($\downarrow$15.00\%), and degradation modulation ($\downarrow$14.17\%). These comparable declines show that contextual guidance, adaptive fusion, degradation conditioning, and semantic supervision each materially contribute to recognition.

\textbf{Effect of Scene-Guided Privileged Context.}
Without mixed-context training, using only scene context obtains 65.00\% accuracy, while using only degraded-reflection context obtains 64.50\%. This comparison isolates the benefit of privileged scene guidance under otherwise identical training and inference inputs. Mixing the two context conditions further improves accuracy from 65.00\% to 66.17\% ($\uparrow$1.17 percentage points), showing that exposure to the reflection-only condition mitigates the train--test context discrepancy.

\textbf{Contextual Feature Stream.}
Removing the contextual feature stream lowers accuracy to 51.17\% ($\downarrow$15.00\%), showing that contextual guidance is central to recovering recognition-relevant reflection content.

\textbf{Cross-Attention.}
Replacing cross-attention with channel-wise addition lowers accuracy to 49.83\% ($\downarrow$16.34\%), indicating that learned feature selection is more effective than uniform fusion.

\textbf{Degradation Modulation.}
Removing the $\gamma/\beta$ affine transformation lowers accuracy to 52.00\% ($\downarrow$14.17\%), supporting the need to adapt features to different degradation conditions.

\textbf{Scene Consistency Loss.}
Removing $\mathcal{L}_{\mathrm{scene}}$ lowers accuracy to 51.00\% ($\downarrow$15.17\%) and scene consistency from 0.49300 to 0.49190, suggesting that the loss primarily preserves recognition-relevant semantics rather than substantially changing average feature similarity.

\subsection{Cross-Model Enhancement Analysis}

\begin{figure}[ht]
  \centering
  \includegraphics[width=\linewidth]{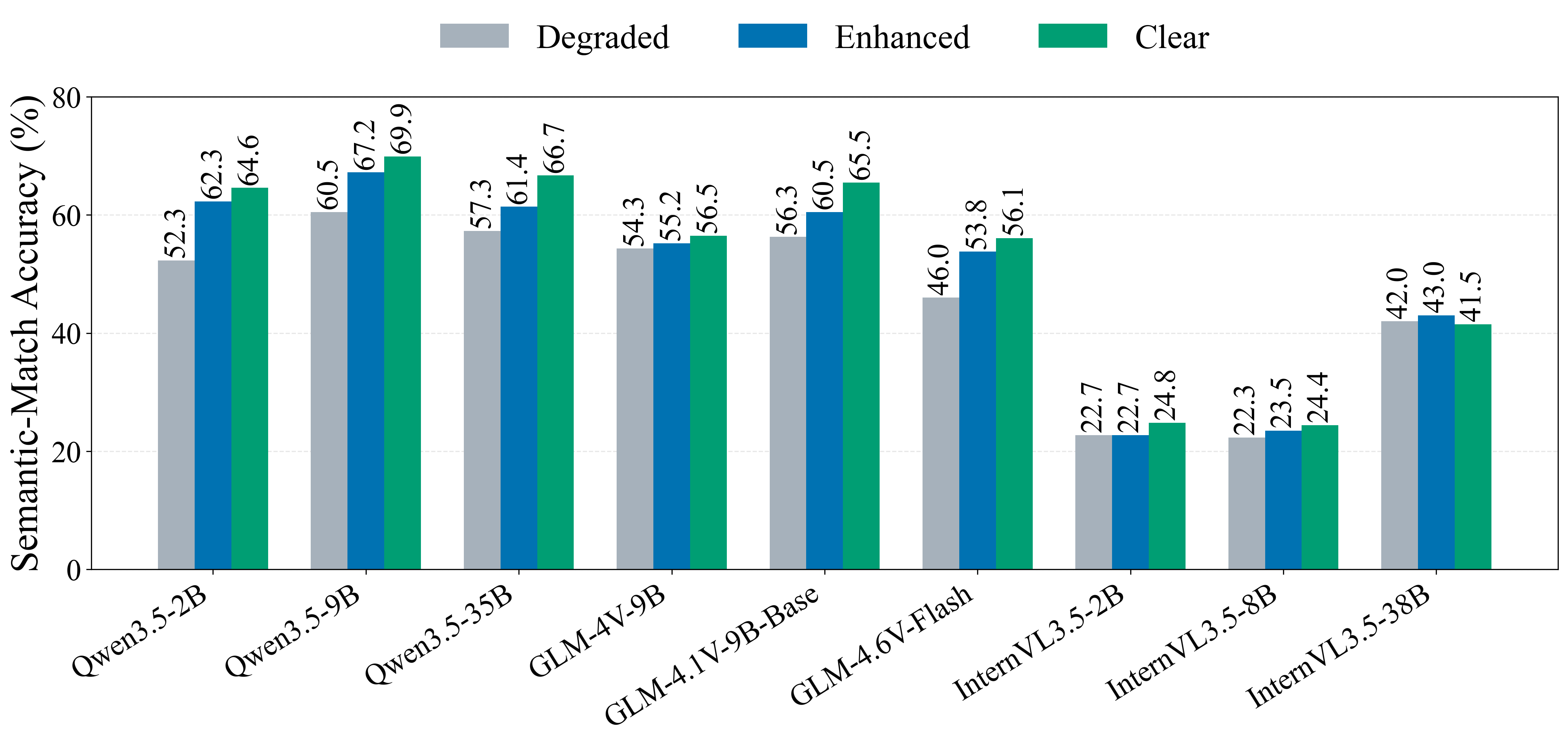}
    \caption{Semantic-match accuracy of nine VLM configurations under degraded, enhanced, and clear conditions. REDA-Net improves accuracy for eight models and leaves InternVL3.5-2B unchanged.}
  \label{fig:accuracy_comparison}
\end{figure}

We evaluate nine Qwen, GLM, and InternVL configurations on degraded, enhanced, and clear-reference inputs (Fig.~\ref{fig:accuracy_comparison}).

Enhancement improves eight of nine models, leaves InternVL3.5-2B unchanged, and benefits Qwen models consistently. The smaller and heterogeneous changes for GLM and InternVL indicate architecture-dependent transfer. Enhanced accuracy remains below the clear-reference accuracy for eight models, whereas InternVL3.5-38B exceeds it.

\subsection{Efficiency Analysis}

Table~\ref{tab:efficiency} reports parameter counts and latency on a Raspberry Pi 5. LRNet and REDA-Net require 1.2M/8.83~ms and 5.0M/114.86~ms, respectively (123.69~ms combined), whereas Qwen3.5-0.8B requires 803M/3.41~s. The full pipeline totals 809.2M parameters and 3.53~s; the VLM therefore dominates both model size and end-to-end inference latency (Suppl. B.2).

\begin{table}[ht]
  \caption{Parameter counts and inference latencies of each module and the full model evaluated on Raspberry Pi 5.}
  \label{tab:efficiency}
  \centering
  \begin{tabular*}{\linewidth}{@{\extracolsep{\fill}}lcc@{}}
    \toprule
    Module & Params~(M) & Latency \\
    \midrule
    LRNet & 1.2 & 8.83~ms \\
    REDA-Net & 5.0 & 114.86~ms \\
    VLM & 803 & 3.41~s \\
    \midrule
    Total & 809.2 & 3.53~s \\
    \bottomrule
  \end{tabular*}
\end{table}

\subsection{Qualitative Analysis}

Across all six degradations (Suppl. C.1), U-Net often leaves blur, occlusion artifacts, or distorted structures, whereas REDA-Net better suppresses Iris, Lashes, and Specular interference while preserving color and geometry. In the Blur example, it recovers the reflected insect's contours more clearly.

We further examine 280 real reflections spanning 95 categories. REDA-Net makes contours, color distributions, and local structures more discernible under real capture conditions (Suppl. C.2).

%% file: sections/05_conclusion.tex
\section{Conclusion}
\label{sec:conclusion}

In this paper, we presented the first unified framework for open-vocabulary object recognition from corneal reflections, integrating an optics-guided prompt synthesis pipeline, degradation-aware reflection enhancement, and zero-shot recognition. The paired synthetic dataset supports scene-guided privileged-context training of REDA-Net, allowing the dual-stream enhancement architecture to learn reflection--scene semantic correspondence from paired scene images while requiring only duplicated degraded reflections during inference. The enhanced reflection is subsequently interpreted by a VLM for open-vocabulary recognition. On the controlled synthetic benchmark, our framework increases semantic-match accuracy from 51.50\% to 66.17\% ($\uparrow$14.67\%) over direct inference on degraded reflections, with 3.53~s end-to-end latency on a Raspberry Pi 5 (123.69~ms for localization and enhancement). Qualitative results on real eye reflections further show that the method can recover visually meaningful structures, while broader real-world validation remains necessary. Together, these results establish corneal-reflection enhancement as a step toward privacy-preserving wearable environmental perception.

\section{Privacy and Ethical Considerations}
All real eye images were collected by the authors from consented volunteers (including the authors themselves) with explicit informed consent. Model training uses generated paired samples rather than an externally scraped personal dataset, and deployment performs inference locally without uploading eye images. These choices reduce the exposure of biometric and environmental data and support the privacy-preserving design. Nevertheless, recovered reflections may reveal nearby people, displays, locations, or objects. Deployment should therefore remain opt-in and user-controlled, with data minimization, access control, and limited retention, and should not be used for covert surveillance or to infer information about non-consenting individuals.

%% file: sections/06_appendix.tex
\section{Optics-Guided Synthesis and Dataset}
\label{app:synthesis}

\subsection{Prompt Specification}
\label{app:prompt-specification}
The prompts were executed in Chinese. The English rendering below preserves the operative constraints while factoring out clauses repeated across all prompts. During synthesis, the shared constraints were combined with the corresponding degradation-specific instruction. The six instructions match the degradation categories reported in the experiments.

\begingroup
\small
\paragraph{Base synthesis prompt.}
Generate a photorealistic smartphone macro close-up of one human eye in a horizontal frame with an aspect ratio of approximately 1.58:1. The frame contains only the eye and surrounding skin. Use a dark-brown iris, black pupil, moist transparent cornea, realistic skin pores and fine hairs, natural eyelashes, soft daylight, and neutral white balance. Insert the supplied scene image as the corneal reflection. The reflection follows the spherical corneal surface, with curved projection, radial luminance variation, tear-film highlights, eyelash lines, and realistic blending with the iris. Exclude stylization, beauty filtering, makeup, contact lenses, anatomical errors, additional eyes, a full face, missing reflections, and implausible highlights.

\paragraph{Shared edit constraints.}
Use the input image as the sole basis for a local edit rather than regenerating it. Preserve composition, eye shape, gaze, eyelids, sclera ratio, pupil, skin texture, facial marks, illumination, exposure, white balance, and global color. Modify only the designated degradation and do not introduce unrelated highlights, noise, masks, blur, distortion, or occlusion. Preserve a photorealistic macro-photography appearance.

\paragraph{Iris.}
Strongly increase natural high-frequency iris texture, including radial fibers, contraction furrows, pigmentation, alternating dark patterns, and irregular granularity. The iris texture must fragment and suppress the corneal reflection until only low-contrast intensity structures and broken color regions remain; a complete reflection with clearly identifiable boundaries is prohibited.

\paragraph{Specular.}
Overlay a continuous, directional curved-surface highlight on the reflected object rather than on empty regions or uniformly across the reflection. Use a bright center, smooth edge falloff, and a slight tear-film halo. The underlying reflection remains present but becomes overexposed, low-contrast, and detail-poor. Do not replace the effect with random white spots, fog masks, or iris interference.

\newpage

\paragraph{Lashes.}
Add multiple realistic dark lines produced by upper-eyelash reflections across the most discriminative regions of the reflected object. Preserve the underlying reflection and its local sharpness; recognition difficulty must arise from thin, curved, directionally consistent eyelash lines rather than direct blur, deletion, or global resolution reduction.

\paragraph{Distortion.}
Increase convex-mirror mapping caused by corneal curvature while reducing the effective reflection area. Compress the object into a smaller region and apply nonlinear bending, stretching, squeezing, and stronger peripheral compression. Keep the underlying reflection sharp and do not substitute blur, occlusion, highlights, or noise for geometric distortion.

\paragraph{Blur.}
Reduce the effective pixel density and detail fidelity of the reflected object until only its approximate silhouette, principal intensity distribution, and coarse color regions remain. Preserve the reflection's position, size, and content; do not delete or occlude the object or add highlights, iris texture, eyelash lines, or additional spherical distortion.

\paragraph{Color.}
Change only the brown iris to a natural green while preserving its radial fibers, texture, shading, boundary, black pupil, and corneal reflection. The green must resemble a real iris rather than a fluorescent or cosmetic contact lens. Preserve the skin, sclera, eyelashes, facial marks, exposure, and white balance.
\endgroup

\subsection{Synthetic Dataset Overview}
\label{app:dataset-overview}
\begin{figure*}[t]
    \centering
    \includegraphics[width=\linewidth]{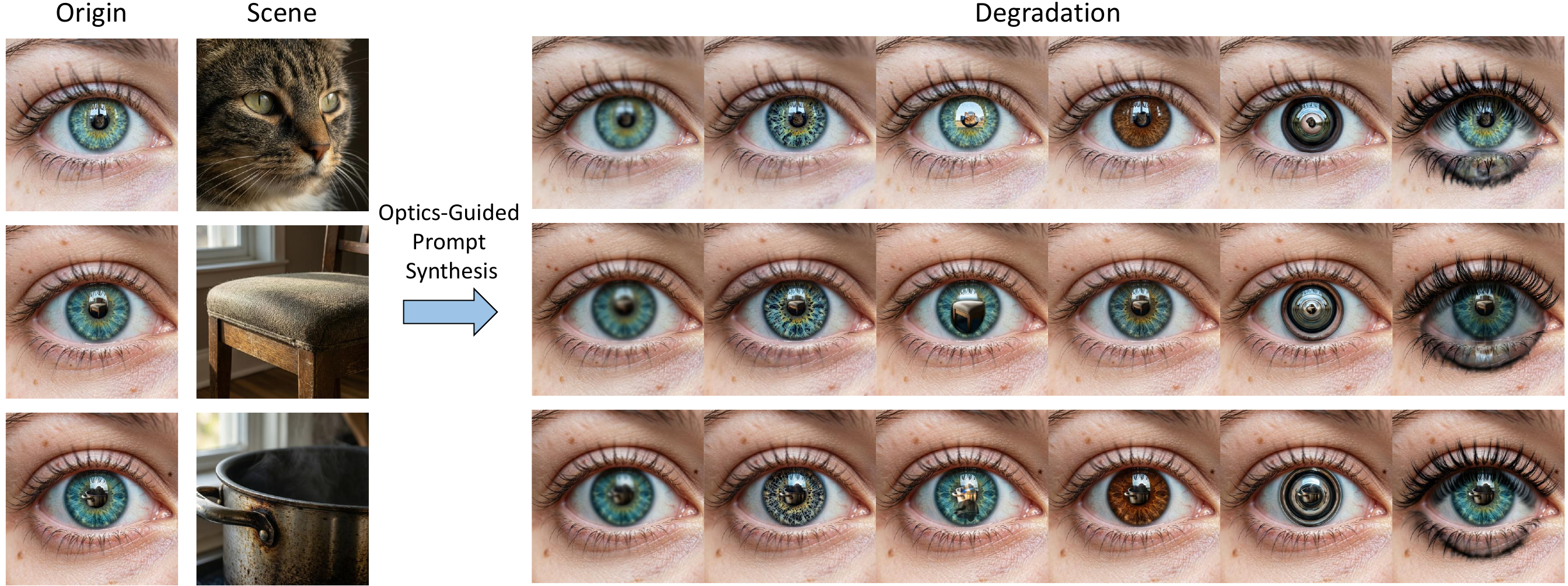}
    \caption{Overview of our dataset. Each row shows an original eye image and its paired scene image on the left, followed by the Specular, Lashes, Iris, Distortion, Color, and Blur degradations on the right.}
    \label{fig:dataset}
\end{figure*}

The source scenes and reference eyes, together with examples of all six degradation types, are summarized in Fig.~\ref{fig:dataset}.

\FloatBarrier
\section{Implementation and Deployment Details}
\label{app:implementation}

\subsection{Training and Implementation Details}
\label{app:training-details}
\paragraph{LRNet.}
LRNet normalizes inputs to $[-1,1]$, rejects landmarks beyond $1.5\times$ the mean keypoint distance, and crops with a $1.15\times$ margin.

\paragraph{REDA-Net and losses.}
The REDA-Net contextual encoder uses a frozen ResNet-18 truncated at a mid-level stage, followed by a $1\times1$ projection to 96 channels. The perceptual and scene losses use frozen VGG-19 conv3\_3 and conv4\_3 features, respectively.

\paragraph{Optimization and reproducibility.}
AdamW is configured with weight decay $10^{-4}$, gradient clipping at 1.0, EMA decay 0.999, and CosineAnnealingLR with $\eta_{\min}=10^{-7}$ and $T_{\max}$ equal to the total epochs. Phase 2 resumes from \texttt{checkpoint\_best.pth}; the contextual encoder remains frozen in both phases. Training uses \texttt{nn.DataParallel}. Seed 42 partitions the 900 development groups into training and validation subsets, but no global training seed or deterministic cuDNN setting is used.

\newpage
\subsection{Edge-Device Evaluation Setup}
\label{app:edge-device}
Figure~\ref{fig:device} shows the Raspberry Pi development board and wearable USB eye-camera setup used for on-device evaluation.

\begin{center}
    \centering
    \includegraphics[width=\linewidth]{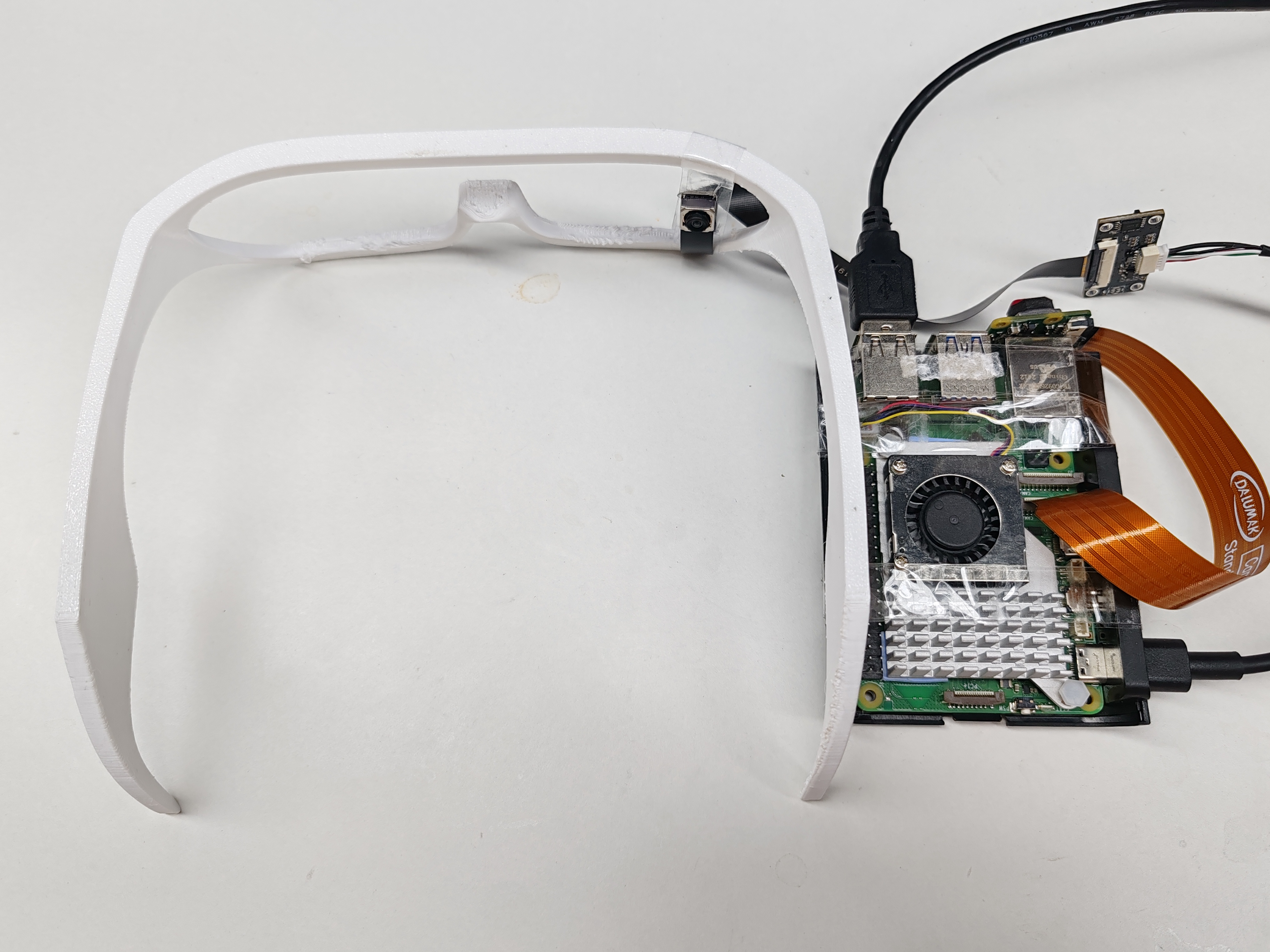}
    \captionof{figure}{Experimental hardware used for on-device evaluation, including the Raspberry Pi development board and the USB eye camera mounted on the wearable frame.}
    \label{fig:device}
\end{center}

\clearpage
\onecolumn
\section{Additional Analysis}
\label{app:qualitative}

\subsection{Synthetic Degradation Comparisons}
\label{app:synthetic-qualitative}

\begin{center}
    \centering
    \includegraphics[width=0.9\textwidth]{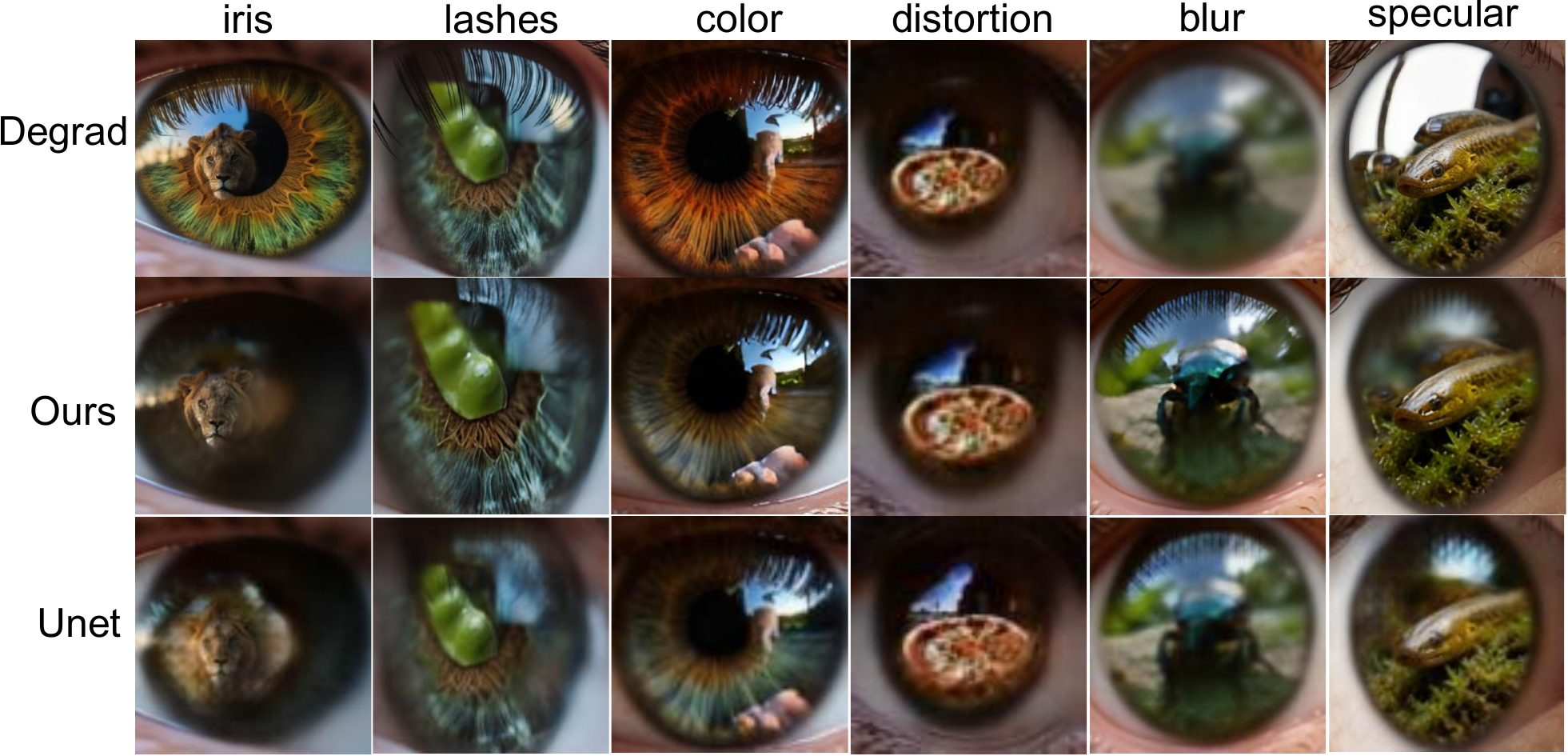}
    \captionof{figure}{Qualitative comparison under the Iris, Lashes, Color, Distortion, Blur, and Specular degradations. The rows show degraded inputs, our results, and Unet results, respectively.}
    \label{fig:baseline_visual}
\end{center}

\subsection{Exploratory Recognition on Real Eye Reflections}
\label{app:real-recognition}
The real-image collection contains 280 corneal-reflection images spanning 95 object categories. Direct VLM inference on the original reflections achieved 1\% semantic-match accuracy, whereas inference after REDA-Net enhancement achieved 6\%. This exploratory gain motivates further evaluation on a controlled benchmark with a documented acquisition protocol, predefined data splits, and broader capture conditions. Figure~\ref{fig:real} presents illustrative correct and incorrect recognition outcomes.

\begin{center}
    \centering
    \includegraphics[width=0.95\textwidth]{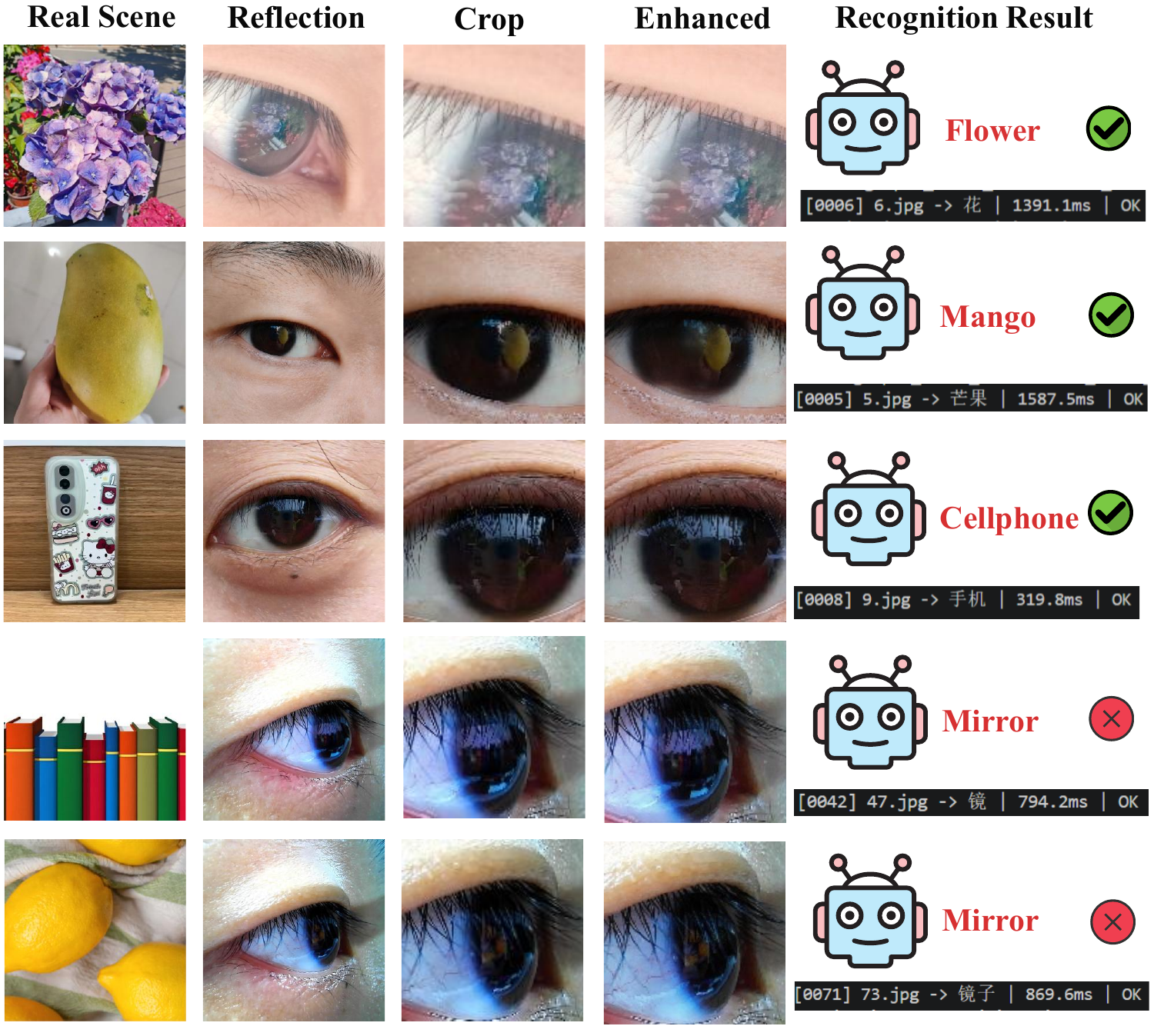}
    \captionof{figure}{Illustrative results on real eye reflections. The columns show the source scene, captured reflection, localized crop, enhanced output, and recognition result. The examples include correct and incorrect recognition outcomes under varying eyelash occlusion, reflection strength, and illumination.}
    \label{fig:real}
\end{center}